\documentclass{article}
\usepackage{microtype}
\usepackage{graphicx}
\usepackage{enumitem}
\usepackage{booktabs}
\usepackage[table]{xcolor}
\usepackage{multirow}
\usepackage{amsmath,amssymb}
\usepackage{hyperref}

\usepackage{icml2027}
\makeatletter\renewcommand{\Notice@String}{\ICML@preprint}\gdef\ispreprint{1}\makeatother
\icmlshowauthorstrue
\AtBeginDocument{\hypersetup{pdftitle={DR-JEPA: Dead Reckoning with JEPA World Models for Long-Horizon Manipulation under Unreliable Vision},pdfauthor={Yonghao Wang, Yunpeng Zhang, Dalong Du, Shuai Shen, Yang Li},pdfsubject={}}}

\newcommand{\papertitle}{DR-JEPA: Dead Reckoning with JEPA World Models for Long-Horizon Manipulation under Unreliable Vision}
\newcommand{\ours}{DR-JEPA}
\icmltitlerunning{DR-JEPA: Dead Reckoning with JEPA World Models}

\makeatletter\renewenvironment{abstract}{\centerline{\large\bf Abstract}\vspace{-0.12in}\begin{list}{}{\leftmargin=0.5em\rightmargin=0.5em\topsep=6pt}\item\relax}{\par\end{list}\vskip -0.1in}\makeatother
\begin{document}\raggedbottom\AddToHookNext{shipout/after}{\global\flushbottom}
\twocolumn[
  \icmltitle{\papertitle}
  \begin{icmlauthorlist}
    \icmlauthor{Yonghao Wang}{buaa}
    \icmlauthor{Yunpeng Zhang}{synapx}
    \icmlauthor{Dalong Du}{synapx}
    \icmlauthor{Shuai Shen}{buaa}
    \icmlauthor{Yang Li}{buaa,bme}
  \end{icmlauthorlist}
  \icmlaffiliation{buaa}{School of Automation Science and Electrical Engineering, Beihang University}
  \icmlaffiliation{synapx}{SynapX}
  \icmlaffiliation{bme}{School of Biological Science and Medical Engineering, Beihang University}
  \icmlcorrespondingauthor{Shuai Shen}{shens@buaa.edu.cn}
  \icmlkeywords{Machine Learning}
  \vskip 0.12in
]
\printAffiliationsAndNotice{}

\begin{abstract}
JEPA world models learn to predict the consequences of actions in a compact latent space. However, most existing methods focus on short-horizon visual goal reaching. Recent methods combine JEPA with behavior cloning to solve more complex tasks, making it difficult to isolate the contribution of the world model itself. Moreover, the predictive ability of JEPA remains underused during execution, which still relies heavily on the latest observation. We propose \ours{}, a lightweight JEPA world model that jointly learns forward and inverse dynamics to build a shared latent space for prediction and control. In this space, \ours{} decomposes long-horizon language-conditioned tasks into subgoals and reaches them through inverse dynamics, without imitating expert actions or performing online search. During execution, the forward predictor estimates the robot's current state from executed actions, as in \emph{dead reckoning}. This estimate, which we call the belief state, is corrected by new observations and guides both subgoal prediction and action generation. The robot can thus continue acting when frames are missing, delayed, or corrupted. With only 30M parameters, a single \ours{} model handles all 40 tasks across four LIBERO suites and is further validated on OGBench and Push-T. Even with one image every 50 steps, twice the subgoal horizon, it still achieves 75.7\% average success on LIBERO. Under stale camera streams in LIBERO-VPro, it achieves the highest success rate (58.9\%) among vision-language-action models and world action models, using only a single camera. Code is available at \url{https://anonymous.4open.science/r/DR-JEPA}.
\end{abstract}

\begin{figure}[t]
  \centering
  \includegraphics[width=\columnwidth]{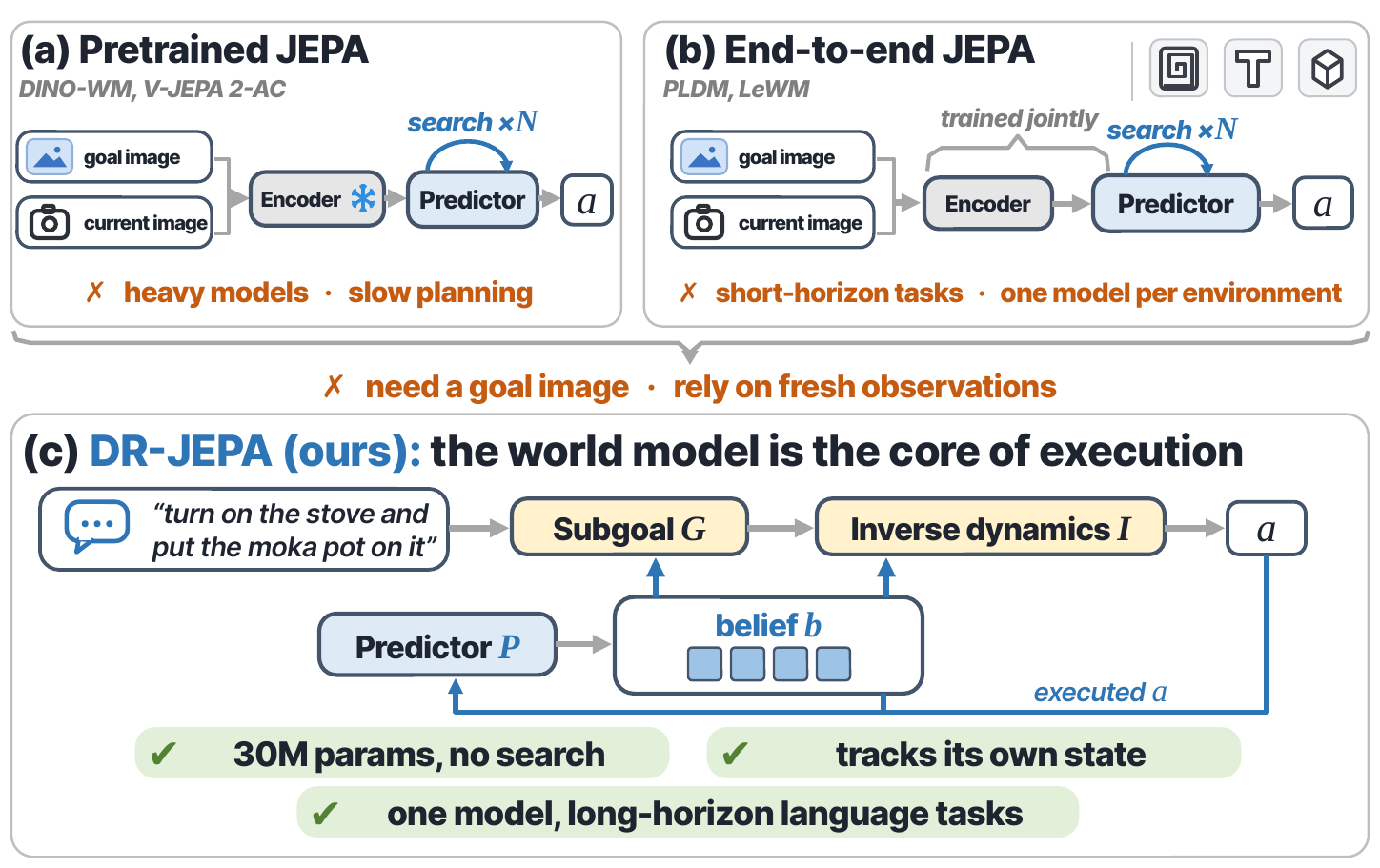}
  \caption{Existing JEPA world models (a, b) use the predictor to search for actions. In \ours{} (c), it tracks the belief state that drives execution.}
  \label{fig:paradigm}
\end{figure}

\section{Introduction}
\label{sec:introduction}

\begin{figure*}[t]
  \centering
  \includegraphics[width=\textwidth]{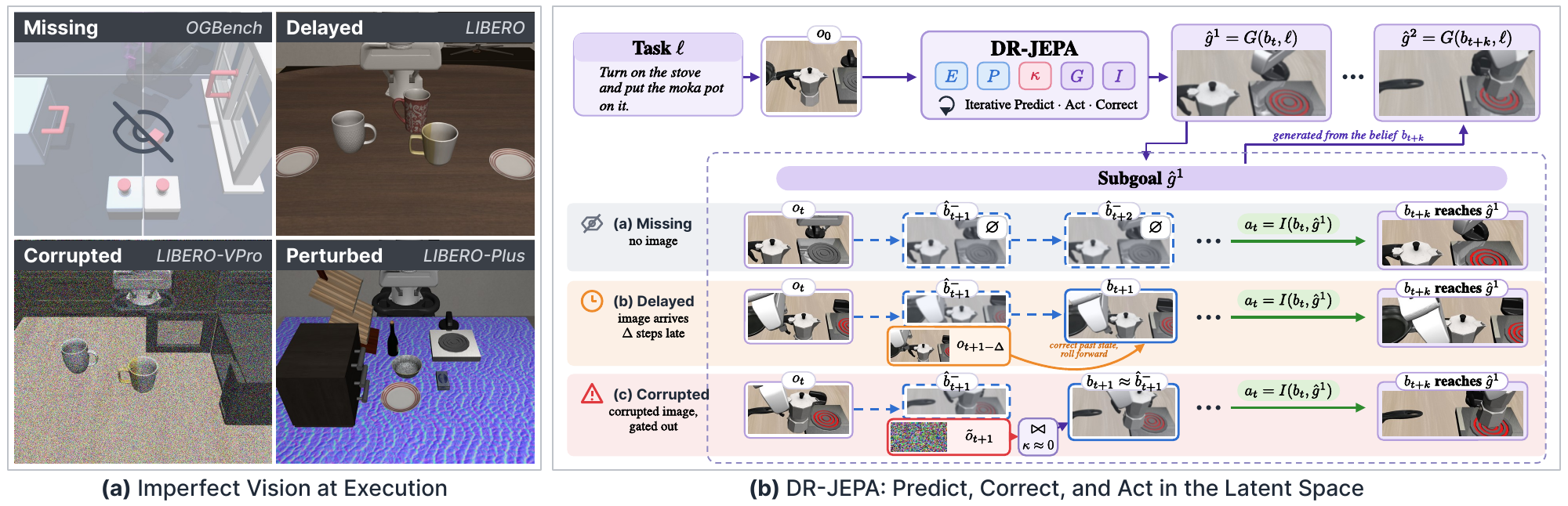}
  \caption{Overview of \ours{}. (a) Frames can be missing, delayed, corrupted, or perturbed during execution. (b) \ours{} acts from a belief state that its forward predictor keeps up to date between frames.}
  \label{fig:teaser}
\end{figure*}

World models let a robot anticipate how the world will change before it acts, by predicting the consequences of actions~\citep{worldmodels,dreamer}. JEPA world models make this prediction in a compact latent space. They neither reconstruct pixels nor require rewards, and learn from offline trajectories how actions change the latent state~\citep{jepa,dinowm,vjepa2,pldm,lewm}. In particular, LeWM~\citep{lewm} trains the encoder and predictor jointly and end-to-end from pixels, yielding a small and fast world model. The learned latent space supports visual control. Given a goal image, actions can be selected through online search or generated directly by an inverse dynamics model~\citep{lewm,gcidm,intact}.

However, extending JEPA world models to long-horizon robotic manipulation remains challenging, as illustrated in Figure~\ref{fig:paradigm}. As shown in Figure~\ref{fig:paradigm}(a), pretrained JEPA world models such as DINO-WM and V-JEPA~2-AC build on large encoders. They select actions through computationally expensive online search~\citep{dinowm,vjepa2}. As shown in Figure~\ref{fig:paradigm}(b), end-to-end models such as PLDM and LeWM are small and fast. Yet they have mostly been applied to navigation and short-horizon manipulation~\citep{pldm,lewm}. Both approaches specify the task with a goal image and plan without hierarchical decomposition, limiting their applicability to long-horizon language-conditioned manipulation.

\looseness=-1 Recent methods have extended JEPA world models to more complex manipulation tasks by combining them with behavior cloning on expert actions~\citep{psgjepa,lewam}. While effective, this makes it difficult to isolate the contribution of the world model from that of expert imitation. This naturally raises a question: \emph{Can a lightweight JEPA world model complete long-horizon manipulation without imitating expert actions or performing online search?} More fundamentally, the predictive ability of JEPA remains underused during execution. Planning-based methods use the predictor to anticipate the outcomes of candidate actions~\citep{dinowm,vjepa2,lewm}, but rarely exploit it to infer the current state from actions already executed. Execution therefore depends heavily on fresh observations and becomes unreliable when camera frames are missing, delayed, or corrupted, as illustrated in Figure~\ref{fig:teaser}(a).

\looseness=-1 Motivated by these findings, our key insight is that a JEPA world model should be neither a mere auxiliary objective for representation learning nor a tool used only for planning, but the core of execution: in a single latent space, it decides \emph{where to go} and \emph{how to get there} while keeping track of \emph{where the robot is}. To this end, we propose \ours{}, a JEPA-based architecture that robustly completes long-horizon language-conditioned tasks even when the camera input is unreliable, as shown in Figure~\ref{fig:paradigm}(c). Specifically, as illustrated in Figure~\ref{fig:teaser}(b), our \ours{} uses a language-conditioned predictor to plan subgoals in the latent space, and a subsequent inverse dynamics model turns these subgoals into actions that reach them. Then, based on the executed actions, the forward predictor updates its estimate of the robot's current state. This mechanism extends the principle of \emph{dead reckoning} from classical navigation to learned latent spaces. We refer to this estimate as the \emph{belief state}, which guides both action selection and subgoal generation. The belief state is corrected whenever a new visual frame arrives. When frames are missing, the robot continues to act based on its predicted belief state. These modules share one latent space, learned by training the encoder jointly with the forward predictor and the inverse dynamics model. Since a large prediction weight compresses this space and weakens control, we introduce a \emph{rank-preserving term}. End-to-end training also allows us to equip the encoder with a \emph{robust branch} that maps corrupted frames into the same latent space, where they can still correct the belief state.

\looseness=-1 With only 30M parameters, \ours{} performs long-horizon language-conditioned manipulation across all four LIBERO suites~\citep{libero} without imitating expert actions or performing online search. We further evaluate it on OGBench~\citep{ogbench} and Push-T~\citep{diffusionpolicy}. With one image every 50 steps, twice the subgoal horizon, \ours{} achieves 75.7\% average success on LIBERO, while policies that hold the last observation or execute action chunks open-loop almost completely fail. On LIBERO-VPro~\citep{liberovpro}, using only a single camera, it achieves the highest success rate (58.9\%) among the compared methods under stale camera streams. Our contributions are as follows:
\begin{itemize}[leftmargin=*,topsep=2pt,itemsep=1pt,parsep=0pt]
  \item We propose \ours{}, a 30M-parameter framework that brings JEPA directly into the control loop. By jointly learning forward and inverse dynamics across time scales, we unify subgoal prediction, action generation, and state estimation in a shared latent space, enabling expert-free long-horizon manipulation.

  \item We introduce a latent-space \emph{dead reckoning} mechanism that tracks the robot's belief state through executed actions, enabling continuous decision-making even when visual frames are missing, delayed, or corrupted.

  \item We extensively evaluate \ours{} across five benchmarks. It achieves 85.6\% average success across the four LIBERO suites and suffers only a 0.6-point drop under temporary frame corruption on LIBERO-VPro, compared with 12.5--29.1 points for six representative VLA and WAM baselines.
\end{itemize}

\begin{figure*}[t]
  \centering
  \includegraphics[width=\textwidth]{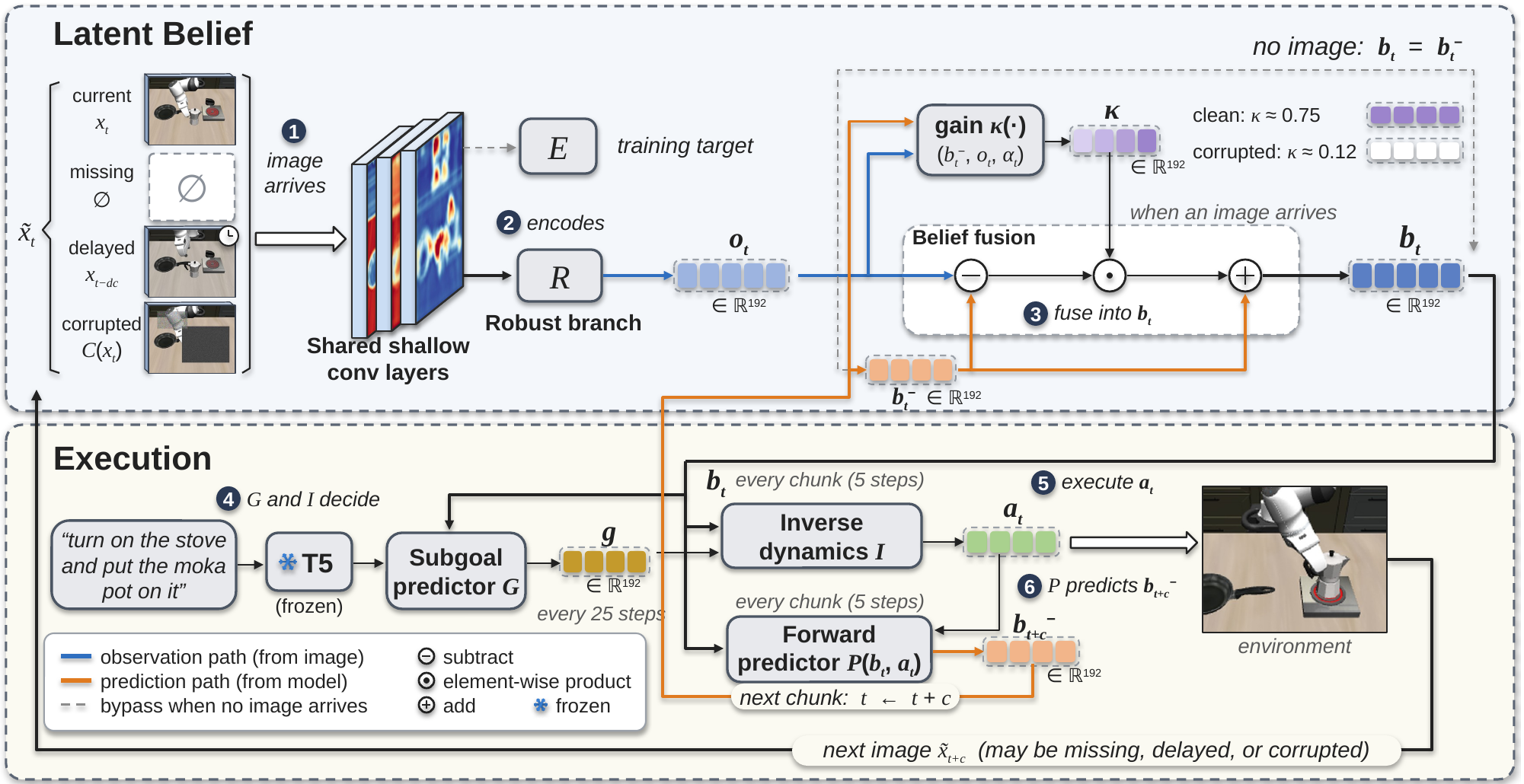}
  \caption{\ours{} at deployment. Top: the robust branch $R$ encodes an incoming image, which may be current, missing, delayed, or corrupted, into an observation $o_t$, and a learned per-dimension gain $\kappa$ fuses it with the predicted belief $b_t^{-}$ into the belief $b_t$. Clean images receive a high gain and corrupted ones a gain near zero, and without an image the belief is the prediction. Bottom: every 25 steps the subgoal predictor $G$ proposes a latent subgoal $g$ from $b_t$ and the instruction, every chunk the inverse dynamics model $I$ acts toward $g$, and the forward predictor $P$ rolls the belief forward with the executed action. Blue marks the observation path and orange the prediction path.}
  \label{fig:method}
\end{figure*}

\section{Related Work}
\label{sec:related}

\paragraph{JEPA world models.} LeWM~\citep{lewm}, V-JEPA~2-AC~\citep{vjepa2}, and their subgoal and hierarchical extensions (SAGE~\citep{sage}, FF-JEPA~\citep{ffjepa}, H-JEPA~\citep{hjepa}, RS-JEPA~\citep{rsjepa}) select actions through search, which makes each decision costly. Recent work such as GC-IDM~\citep{gcidm}, INTACT~\citep{intact}, and HIJP~\citep{hijp} removes search with goal-conditioned inverse dynamics, but tasks are still specified by goal images, evaluation is limited to short horizons, and the forward predictor is used at most for planning, leaving execution dependent on a fresh observation at every step. In a shared latent space, \ours{} replaces goal images with language-conditioned subgoals for long-horizon manipulation without search and uses the forward predictor to track the robot's own state during execution, so that prediction takes part in every decision.

\paragraph{World action models.} World action models (WAMs) use predictions of the future to support action generation~\citep{fastwam,lawam}. Early methods such as UniPi~\citep{unipi} and SuSIE~\citep{susie} generate future videos or subgoal images in pixel space with diffusion models~\citep{difftalk}, but iterative pixel generation is costly. GR-1~\citep{gr1}, UVA~\citep{uva}, VPP~\citep{vpp}, Fast-WAM~\citep{fastwam}, and LaWAM~\citep{lawam} model video and actions jointly or use future prediction only during training to reduce inference cost, but they still build on large pretrained models, learn actions from expert demonstrations, and do not use prediction to track the robot's own state at inference. \ours{} performs both prediction and control in a JEPA latent space with about 30M parameters, without imitating expert actions.

\paragraph{Acting under unreliable vision.} In real-world deployment, camera frames are often missing, delayed, or corrupted~\citep{passcritic}. The LIBERO-VPro benchmark~\citep{liberovpro} shows that mainstream vision-language-action models and world action models rely heavily on the current frame and degrade sharply when observations are missing or stale. Recurrent state-space models such as PlaNet~\citep{planet} and Dreamer~\citep{dreamer} maintain a belief over the state by filtering in a latent space, but they rely on pixel reconstruction and mainly serve reward-driven reinforcement learning. \ours{} instead uses the predictive ability of the JEPA world model to infer the belief state from executed actions. Unlike world models built on frozen pretrained representations such as DINO-WM~\citep{dinowm}, \ours{} trains its encoder end-to-end, which allows a robust branch that maps corrupted frames into the same latent space before fusing them with the belief state.

\section{Method}
\label{sec:method}

As shown in Figure~\ref{fig:method}, \ours{} performs prediction and control in a shared latent space. We first define the problem (\S\ref{sec:problem}) and then describe \ours{} around three questions: \emph{where to go} (\S\ref{sec:subgoal}), \emph{how to get there} (\S\ref{sec:idm}), and \emph{where the robot is} (\S\ref{sec:belief}). Finally, we describe the two-stage training procedure (\S\ref{sec:training}) and deployment (\S\ref{sec:deployment}).

\subsection{Problem Setting}
\label{sec:problem}

We study long-horizon language-conditioned manipulation when the camera input is unreliable. Given an instruction $\ell$ and an initial image $x_0$, the robot must produce a sequence of actions that completes the task. It executes actions $a_t\in\mathbb{R}^7$ in chunks $\mathbf{a}_t=a_{t:t+c}$ of $c=5$ control steps.

Ideally, the robot would receive the clean current image $x_t$ before each chunk. In practice, the received image $\tilde{x}_t$ may be the current frame $x_t$, missing ($\varnothing$), delayed by $d$ chunks ($x_{t-dc}$), or corrupted ($\mathcal{C}(x_t)$). The robot can detect missing frames but cannot directly determine whether a received image is delayed or corrupted.

The robot uses an encoder $E$ to map a clean image $x_t$ to a latent state $z_t=E(x_t)\in\mathbb{R}^D$. In practice, however, it cannot always obtain $x_t$, so we maintain an estimate $b_t$ of $z_t$, called the \emph{belief state}. The robot initializes its belief from the first image $x_0$ and makes subsequent decisions from its current belief and the instruction.

\subsection{Where to Go: Language-Conditioned Subgoals}
\label{sec:subgoal}

Long-horizon manipulation usually requires the robot to complete several intermediate steps in sequence. Even when the instruction stays the same, the state the robot should reach next changes as the task progresses.

We therefore introduce a language-conditioned subgoal predictor $G$. Given the current belief $b_t$ and the instruction embedding $e(\ell)$ from a frozen T5 encoder~\citep{t5}, $G$ predicts how the latent state should change over the next $K=25$ steps.

We draw $N=8$ samples from the predicted distribution of latent displacements and add their mean to the current belief to obtain the subgoal,
\begin{equation}
    \begin{aligned}
        \Delta_j &\sim G(\cdot\mid b_t,e(\ell)),\\
        g &= b_t+\frac{1}{N}\sum_{j=1}^{N}\Delta_j.
    \end{aligned}
    \label{eq:subgoal}
\end{equation}
By conditioning each prediction on the current belief, \ours{} can generate a sequence of subgoals from a single instruction.

\subsection{How to Get There: Goal-Conditioned Inverse Dynamics}
\label{sec:idm}

The subgoal $g$ specifies the state the robot should reach. Since the current belief and the subgoal lie in the same latent space, a goal-conditioned inverse dynamics model $I$ can directly infer the actions that move the robot toward the goal.

Given the current belief $b_t$, the subgoal $g$, and the number of steps $r_t$ left to reach it, $I$ outputs the next action chunk,
\begin{equation}
    \mathbf{a}_t=I(b_t,g,r_t).
    \label{eq:idm}
\end{equation}
Whenever a new subgoal is proposed, we set $r_t=K$. After each executed chunk, the remaining horizon decreases by $c$.

While the subgoal stays fixed, the robot updates its belief and adjusts its actions every $c$ steps. Long-horizon manipulation is thus decomposed into a sequence of short-horizon goal-reaching problems, without online search.

Even without the inverse dynamics model at inference, the learned world model can directly support action planning via CEM~\citep{cem} without retraining, as detailed in Appendix~\ref{app:baselines}.

\subsection{Where the Robot Is: Latent-Space Dead Reckoning}
\label{sec:belief}

After executing the action chunk $\mathbf{a}_t$, the robot must update its state to generate the next action chunk or predict a new subgoal. However, the next image may be missing, delayed, or corrupted.

A JEPA world model predicts how actions change the latent state. We use this ability to track the robot's state from the actions it has actually executed, as in \emph{dead reckoning}. Whenever a new image arrives, it provides an opportunity to correct the prediction.

\paragraph{Prediction.}
When visual observations are far apart, chaining one-step predictions accumulates error. We therefore use a multi-step forward predictor $P$ that predicts the change in the latent state over the entire sequence of executed actions in one pass~\citep{fastlewm}.

Let $t'$ be the start of the current prediction interval, initially $0$. After executing $\mathbf{a}_t$, $P$ predicts the next state from the starting belief $b_{t'}$ and the actions executed since then,
\begin{equation}
    b_{t+c}^-
    =b_{t'}+P(b_{t'},\mathbf{a}_{t':t+c},t+c-t').
    \label{eq:prediction}
\end{equation}
We call $b_{t+c}^-$ the predicted belief. If no new image arrives, it directly becomes the updated belief, $b_{t+c}=b_{t+c}^-$.

As long as no correction is made, $P$ starts from the same belief and takes a progressively longer action sequence. A single prediction covers up to six chunks. For longer gaps, we restart from the predicted belief every six chunks.

\paragraph{Correction.}
When a new image arrives, the robot uses it to correct the drift accumulated during prediction. Since the received image may be visually perturbed, we use a robust branch $R$ of the encoder to map it into the same latent space as the predicted belief, $o_{t+c}=R(\tilde{x}_{t+c})$.

Even a robust encoder cannot recover information that is entirely lost from an image. We therefore learn how much to trust each observation. Inspired by Kalman filtering~\citep{kalman}, we introduce a per-dimension gain $\kappa$ and update the belief as
\begin{equation}
    \begin{aligned}
        \kappa_{t+c}
        &=\kappa(b_{t+c}^-,o_{t+c},\alpha_{t+c}),\\
        b_{t+c}
        &=b_{t+c}^-+\kappa_{t+c}\odot(o_{t+c}-b_{t+c}^-),
    \end{aligned}
    \label{eq:correction}
\end{equation}
where $\alpha_{t+c}$ is the time since the last image and each gain lies in $[0,1]$.

When the image agrees with what the executed actions should have produced, a high gain lets it correct the drift in the prediction. When the image contradicts the prediction, as a corrupted frame may do, a low gain keeps the belief close to the prediction. Because the gain is per dimension, an image can correct some parts of the state while the rest follows the prediction.

An image may also disagree with the prediction because it was taken earlier. Since the delay is unknown, we estimate when the image was taken by matching its latent observation against the current prediction and the beliefs of recent chunks. A delayed image is then fused with the corresponding past belief and rolled forward by $P$ using the actions executed since then (Appendix~\ref{app:details}).

After a correction, the next prediction starts from the corrected belief, $t'\leftarrow t+c$.

The updated belief $b_{t+c}$ is used to generate the next action chunk (\S\ref{sec:idm}) and, at the end of the current subgoal period, to predict a new subgoal (\S\ref{sec:subgoal}). The robot can therefore continue making decisions at both levels even without new visual observations.

\begin{algorithm}[t]
  \caption{Deployment of \ours{}}
  \label{alg:deployment}
  \begin{algorithmic}
    \STATE {\bfseries Input:} instruction $\ell$, first image $x_0$
    \STATE $b \leftarrow R(x_0)$
    \FOR{$t = 0, c, 2c, \dots$}
      \IF{$t \bmod K = 0$}
        \STATE $g \leftarrow b + \frac{1}{8}\sum_{j=1}^{8} \Delta_j$, \; $\Delta_j \sim G(\cdot \mid b, e(\ell))$; \; $r \leftarrow K$
      \ENDIF
      \STATE Execute $\mathbf{a}_t \leftarrow I(b, g, r)$; \; $r \leftarrow r - c$
      \STATE $b \leftarrow b^{-}_{t+c}$ via Eq.~\eqref{eq:prediction} with the executed actions $\mathbf{a}_{t':t+c}$
      \IF{an image has arrived}
        \STATE $b \leftarrow$ correction step with $R$ and $\kappa$ (rolled forward if delayed)
      \ENDIF
    \ENDFOR
  \end{algorithmic}
\end{algorithm}

\subsection{Two-Stage Training}
\label{sec:training}

The components above share a single latent space. The state predicted from executed actions must support both subgoal prediction and action generation. Likewise, a subgoal predicted from demonstration videos must be usable by the inverse dynamics model. We train \ours{} in two stages to learn such a representation and use it for control.

We use two datasets. Non-expert interaction trajectories $\mathcal{D}_{\mathrm{int}}$ contain images and executed actions. Action-free demonstration videos $\mathcal{D}_{\mathrm{vid}}$ contain only images and instructions. Expert action labels are not used, except on Push-T, whose only data are demonstrations (Appendix~\ref{app:data}).

\subsubsection{Stage 1: Learning a Shared Latent Space}

We train the encoder $E$, a ResNet-18~\citep{resnet}, from scratch on the clean frames and actions of $\mathcal{D}_{\mathrm{int}}$, jointly with a one-step forward predictor $F$ and the inverse dynamics model $I$.

\paragraph{Forward prediction.}
As in LeWM~\citep{lewm}, $F$ predicts the latent state one chunk ahead from the recent latent history and the executed action chunk, with the loss
\begin{equation}
    \mathcal{L}_{\mathrm{pred}}
    =\|F(z_{t-c},z_t,\mathbf{a}_t)-z_{t+c}\|_2^2.
    \label{eq:pred_loss}
\end{equation}
SIGReg~\citep{lejepa} keeps the latent distribution close to an isotropic Gaussian to prevent collapse ($\mathcal{L}_{\mathrm{SIG}}$).

\paragraph{Inverse dynamics.}
Prediction alone does not ensure that the latent space retains the information needed for control. Two states that are close in the latent space may still require different actions to reach the same goal. We therefore train $I$ jointly with the encoder.

For a state $z_t$, we sample a hindsight goal $z_{t+k}$ 5 to 40 steps ahead in the same trajectory. Given the two states and their temporal distance $k$, $I$ predicts the first action chunk that led toward the goal,
\begin{equation}
    \mathcal{L}_{\mathrm{IDM}}
    =\|I(z_t,z_{t+k},k)-\mathbf{a}_t\|_2^2.
    \label{eq:idm_loss}
\end{equation}
Every reached state is a valid goal for the actions that led to it, so $I$ learns from non-expert interaction~\citep{gcidm,hijp}. Its gradients flow into the encoder through both $z_t$ and $z_{t+k}$, shaping the representations of both the current state and the goal.

\paragraph{Rank preservation.}
Even with SIGReg, we observe that a large prediction weight reduces the variance along some latent directions and weakens inverse dynamics (\S\ref{sec:analysis}). We therefore lift only the weakest directions of the latent covariance $C$. With $\lambda_1,\ldots,\lambda_D$ the eigenvalues of $DC/\mathrm{tr}\,C$, the term
\begin{equation}
    \mathcal{L}_{\mathrm{rank}}
    =-\frac{1}{D}\sum_{i=1}^{D}
    \log\frac{\min(\lambda_i+\epsilon,\tau)}{\tau}
    \label{eq:rank_loss}
\end{equation}
vanishes once every direction exceeds the floor $\tau$.

We jointly train $E$, $F$, and $I$ with the objective
\begin{equation}
    \begin{aligned}
        \mathcal{L}_{1}
        ={}&\mathcal{L}_{\mathrm{IDM}}
        +\lambda_{\mathrm{pred}}\mathcal{L}_{\mathrm{pred}}\\
        &+\lambda_{\mathrm{SIG}}\mathcal{L}_{\mathrm{SIG}}
        +\lambda_{\mathrm{rank}}\mathcal{L}_{\mathrm{rank}}.
    \end{aligned}
    \label{eq:stage1_loss}
\end{equation}
We set $\lambda_{\mathrm{pred}}=0.1$ and give the remaining weights in Appendix~\ref{app:hyper}.

In parallel, the robust branch $R$ learns to map augmented images to the latent states that $E$ gives for the clean images. It shares the early layers of $E$, and the alignment loss updates only the layers specific to $R$ (Appendix~\ref{app:details}).

\subsubsection{Stage 2: Learning Subgoals and Belief Estimation}

With $E$ frozen, we train the subgoal predictor and the belief modules separately in the shared latent space.

\paragraph{Subgoal prediction.}
We train $G$ on action-free demonstration videos $\mathcal{D}_{\mathrm{vid}}$. For each frame $x_t$, we use the frozen encoder to obtain the target displacement
\begin{equation}
    \Delta_t^\star=E(x_{t+K})-E(x_t).
    \label{eq:subgoal_target}
\end{equation}
Given $z_t$ and $e(\ell)$, $G$ learns the conditional distribution of these displacements through flow matching~\citep{flowmatching}.

At deployment, the predicted subgoal in Eq.~\eqref{eq:subgoal} replaces the hindsight goal used to train $I$ in Eq.~\eqref{eq:idm_loss}. This allows \ours{} to learn \emph{where to go} from demonstration videos and \emph{how to get there} from non-expert interaction.

\paragraph{Belief estimation.}
While $F$ shapes the latent space through one-step prediction in Stage~1, $P$ learns to track the robot's state over multiple action chunks in this frozen space. It conditions on all actions executed over the prediction interval and learns to predict the resulting latent displacement.

We then jointly train $P$, $R$, and $\kappa$ on simulated image streams from $\mathcal{D}_{\mathrm{int}}$ with missing, delayed, and corrupted frames. Even when the current image is unavailable to the model, its clean latent state provides a training target for the belief. The objective is
\begin{equation}
    \begin{aligned}
        \mathcal{L}_{\mathrm{bel}}
        =\sum_t\big(
        &\delta_t(b_t)+w\,\delta_t(b_t^-)\\
        &+w\,m_t\delta_t(o_t)
        \big),
    \end{aligned}
    \label{eq:belief_loss}
\end{equation}
where $\delta_t(v)=\|v-\mathrm{sg}(z_t)\|_\sigma^2$ is the variance-normalized distance to the clean latent state. The auxiliary terms ($w=0.5$) keep the prediction and the observation each informative, and $m_t$ masks the observation term on corrupted frames. Appendix~\ref{app:details} provides the training details.

\subsection{Deployment}
\label{sec:deployment}

Algorithm~\ref{alg:deployment} summarizes deployment. Starting from $b_0=R(x_0)$, the robot proposes a subgoal with Eq.~\eqref{eq:subgoal} every $K=25$ steps, generates an action chunk with Eq.~\eqref{eq:idm} every $c=5$ steps, and updates its belief with Eq.~\eqref{eq:prediction} and, when an image arrives, Eq.~\eqref{eq:correction}.

Subgoal prediction is independent of image arrival. Even when the interval between observations exceeds the subgoal horizon, the robot can predict a new subgoal from its updated belief.

\section{Experiments}
\label{sec:experiments}

We study \ours{} through four questions. Q1: Can a small JEPA world model complete long-horizon manipulation from language without imitating expert actions? Q2: Does it keep working when camera frames are missing, delayed, or corrupted? Q3: Does it track the robot's state from executed actions when no image is available? Q4: How do prediction and inverse dynamics shape the latent space, and which components matter for control?

\subsection{Setup}
\label{sec:setup}

\paragraph{Benchmarks.} Our main benchmark is LIBERO~\citep{libero}. Its four suites (Spatial, Object, Goal, and the long-horizon LIBERO-10) contain 40 language-conditioned manipulation tasks. LIBERO-VPro~\citep{liberovpro} perturbs the camera stream of LIBERO during execution and reports results for large vision-language-action models and WAMs. LIBERO-Plus~\citep{liberoplus} perturbs the scene itself. We also evaluate on three visual environments of OGBench~\citep{ogbench} (cube-single, cube-double, and scene) and on Push-T~\citep{diffusionpolicy}.

\paragraph{Observation protocols.} Actions are executed in chunks of 5 steps. In closed loop, an image arrives before every chunk. Missing frames arrive at fixed intervals, at random, or in bursts. Delayed frames follow the camera-staleness protocol of LIBERO-VPro, in which images are delayed by 1, 3, or 5 chunks, frozen, or replayed. Corrupted frames follow its temporary-corruption protocol, which replaces images with black frames or pixel noise in 20 settings. Pixel noise is never used in training. LIBERO-Plus changes the viewpoint, lighting, background, sensor noise, object layout, or initial robot state for a whole episode. Appendix~\ref{app:protocols} gives the details.

\paragraph{Data.} The interaction data of LIBERO start from states along the training demonstrations and continue for 40 steps. Their arm actions are demonstration actions with Gaussian noise of 0.3 to 2 times the action standard deviation, or uniform random actions. In a quarter of the segments, the gripper command is also flipped for a short window. Demonstration actions thus serve only to collect perturbed trajectories. The encoder, the predictors, inverse dynamics, and the gain are all trained on these trajectories, and inverse dynamics learns to output the executed actions. The subgoal predictor uses only the frames of 45 to 50 demonstrations per task, as detailed in Appendix~\ref{app:data}. On OGBench, all components are trained only on the official play data, which scripted policies collect by interacting with the objects at random. The belief there uses the Stage-1 model with the one-step predictor of LeWM.

\paragraph{Metrics and implementation.} A single model is trained on all 40 tasks and evaluated under all protocols. We report success rates over 3 training seeds with 200 episodes per suite and protocol. Differences are tested with a paired sign test over matched episodes. \ours{} has about 30.5M parameters, excluding the frozen T5 encoder, whose instruction embeddings are computed once per task. It takes 3.0\,ms per control step on a single NVIDIA RTX PRO 6000 GPU, plus 4.5\,ms per subgoal. Hyperparameters are listed in Appendix~\ref{app:hyper}.

\begin{table*}[t]
  \caption{Success rate (\%) of \ours{} on LIBERO under different observation protocols. ``Closed'': an image at every chunk. ``Every $n$'': one image every $n$ steps. ``Rand.\ $p$'': an image at each chunk with probability $p$. ``Burst'': Markov drops with an average gap of 10 chunks. ``Delay $d$'': LIBERO-VPro staleness with a delay of $d$ chunks. ``Temp.'': LIBERO-VPro temporary corruption, mean over 20 settings. ``Plus'': mean over six LIBERO-Plus perturbation categories.}
  \label{tab:main}
  \centering
  \small
  \setlength{\tabcolsep}{3.6pt}
  \begin{tabular}{@{}lccccccccccc@{}}
    \toprule
    & & \multicolumn{5}{c}{Missing frames} & \multicolumn{3}{c}{Delayed frames} & Corrupted & Scene \\
    \cmidrule(lr){3-7} \cmidrule(lr){8-10} \cmidrule(lr){11-11} \cmidrule(lr){12-12}
    Suite & Closed$\uparrow$ & Every 25$\uparrow$ & Every 50$\uparrow$ & Rand.\ 0.2$\uparrow$ & Rand.\ 0.1$\uparrow$ & Burst$\uparrow$ & Delay 1$\uparrow$ & Delay 3$\uparrow$ & Delay 5$\uparrow$ & Temp.$\uparrow$ & Plus$\uparrow$ \\
    \midrule
    LIBERO-10 & 75.7 & 66.0 & 60.7 & 67.5 & 57.2 & 69.3 & 69.7 & 66.8 & 62.5 & 74.5 & 28.9 \\
    Goal      & 95.7 & 92.0 & 83.3 & 89.7 & 84.7 & 90.3 & 90.0 & 87.8 & 87.7 & 90.8 & 53.9 \\
    Spatial   & 73.8 & 70.7 & 64.8 & 69.0 & 64.5 & 70.0 & 63.2 & 67.2 & 65.5 & 74.1 & 48.2 \\
    Object    & 97.3 & 94.5 & 93.8 & 95.5 & 93.0 & 95.3 & 93.5 & 97.2 & 96.5 & 95.8 & 42.7 \\
    \midrule
    Average   & 85.6 & 80.8 & 75.7 & 80.4 & 74.8 & 81.2 & 79.1 & 79.8 & 78.0 & 83.8 & 43.4 \\
    \bottomrule
  \end{tabular}
\end{table*}

\begin{table*}[t]
  \caption{Comparison under missing frames on LIBERO-10 and LIBERO-Goal (success rate, \%). $^\dagger$Uses expert actions.}
  \label{tab:baselines}
  \centering
  \small
  \setlength{\tabcolsep}{2.8pt}
  \begin{tabular}{@{}lccccccccc@{}}
    \toprule
    & \multicolumn{5}{c}{LIBERO-10} & \multicolumn{4}{c}{LIBERO-Goal} \\
    \cmidrule(lr){2-6} \cmidrule(lr){7-10}
    Method & Closed$\uparrow$ & Every 25$\uparrow$ & Every 50$\uparrow$ & Rand.\ 0.2$\uparrow$ & Rand.\ 0.1$\uparrow$ & Every 25$\uparrow$ & Every 50$\uparrow$ & Rand.\ 0.2$\uparrow$ & Rand.\ 0.1$\uparrow$ \\
    \midrule
    Hold & -- & 3.8 & 0.0 & 3.2 & 0.5 & 23.3 & 3.2 & 20.8 & 6.0 \\
    Chunking & -- & 61.3 & 1.0 & 7.0 & 0.8 & 75.8 & 8.0 & 32.2 & 11.5 \\
    GRU belief & 75.0 & 45.3 & 27.8 & 40.7 & 24.8 & 86.7 & 80.3 & 86.3 & 79.7 \\
    Expert BC$^\dagger$ & 72.0 & \textbf{82.0} & 0.8 & 14.5 & 1.5 & 76.8 & 4.3 & 28.7 & 11.7 \\
    Expert BC$^\dagger$ + our predictor & 72.0 & 75.5 & 34.0 & 52.5 & 31.3 & 67.7 & 49.3 & 63.2 & 52.0 \\
    \midrule
    \ours{} & \textbf{75.7} & 66.0 & \textbf{60.7} & \textbf{67.5} & \textbf{57.2} & \textbf{92.0} & \textbf{83.3} & \textbf{89.7} & \textbf{84.7} \\
    \bottomrule
  \end{tabular}
\end{table*}

\subsection{Q1: Long-Horizon Manipulation}
\label{sec:q1}

\paragraph{LIBERO.} With an image at every chunk, \ours{} reaches 85.6\% average success on the four LIBERO suites and 75.7\% on LIBERO-10, as shown in Table~\ref{tab:main}. One model handles all 40 tasks, without search or expert action labels. Language is essential. With a mismatched instruction, the model succeeds in none of 600 episodes.

\paragraph{Few demonstrations.} Only the subgoal predictor uses demonstration videos. On four tasks, keeping only 5 videos per task lowers closed-loop success from 80.8\% to 77.5\%, with the interaction data unchanged. The videos mainly tell the robot where to go, and the interaction data teach it how to get there. Appendix~\ref{app:data_eff} further holds out the interaction data of whole tasks.

\paragraph{Beyond LIBERO.} On OGBench, \ours{} reaches 85.7\%, 31.7\%, and 38.7\% on cube-single, cube-double, and scene in closed loop. Among the six offline goal-conditioned methods evaluated by OGBench, only HIQL~\citep{hiql} is higher; Appendix~\ref{app:ogb} gives the full comparison. With one image every 25 steps, \ours{} still reaches 51.3\%, 23.7\%, and 37.0\%, while holding the last image reaches at most 11\%. On Push-T, it reaches 94.2\% with one image every 25 steps, compared with 90.7\% for our reproduction of INTACT~\citep{intact}, as detailed in Appendix~\ref{app:ogb}. Both benchmarks use goal images, so they test the Stage-1 model and the belief without language subgoals.

\subsection{Q2: Control under Unreliable Vision}
\label{sec:q2}

\paragraph{Missing frames.} With one image every 50 steps, twice the subgoal horizon, \ours{} keeps 75.7\% average success on LIBERO, as shown in Table~\ref{tab:main}. Between two images, it must propose the next subgoal from its belief and keep acting toward it. With a random 10\% of images, it keeps 74.8\%. Table~\ref{tab:baselines} compares it with other ways of acting between images. \emph{Hold} runs the same model on the last image. It collapses once images are sparse. \emph{Chunking} trains inverse dynamics without prediction and executes a 25-step action chunk toward each subgoal open-loop. It is competitive only when the image interval matches its chunk. On LIBERO-10, it drops from 61.3\% to 1.0\% when images arrive every 50 instead of 25 steps, while \ours{} keeps 60.7\%. Appendix~\ref{app:robust} shows that longer chunks fail in the same way. All differences between \ours{} and Hold or Chunking under random and 50-step protocols have $p < 10^{-50}$.

\emph{GRU belief} replaces the forward predictor and the gain with a GRU~\citep{gru}. It receives the same inputs and is trained with the same objective. On LIBERO-10, its gap to \ours{} grows from 0.7 points in closed loop to 32.9 points with one image every 50 steps. When both are trained only on random drops, \ours{} is better in 26 of 28 unseen observation settings, including random delays and mixed camera failures, as detailed in Appendix~\ref{app:robust}. The forward predictor is thus what keeps the belief accurate. \emph{Expert BC} is a policy of similar size with the same inputs, trained on expert actions. It is the best method with one image every 25 steps on LIBERO-10, but collapses with irregular or sparser images. Adding our forward predictor raises its success with one image every 50 steps from 0.8\% to 34.0\%, still well below 60.7\% for \ours{}. The belief thus works best together with subgoals and inverse dynamics in the same latent space.

\paragraph{Delayed frames.} \ours{} keeps 78.0\% to 79.8\% average success for delays of 1 to 5 chunks, as shown in Table~\ref{tab:main}. Table~\ref{tab:vpro} compares its staleness results with the models evaluated in LIBERO-VPro. The staleness score averages the three delays, a frozen stream, and a replayed stream. In their protocol, only the third-person camera is stale, and the wrist camera stays current. \ours{} uses only the third-person camera, so all of its input is stale. It still reaches 58.9\%, the highest among all compared models, including LingBot-VA~\citep{lingbotva} (55.8\%), which builds on a large pretrained video model.

\begin{table}[t]
  \caption{LIBERO-VPro success rate (\%), averaged over four suites. Stale: mean over three delays, a frozen stream, and a replayed stream. Baselines are from \citet{liberovpro} and use a third-person and a wrist camera, with only the former stale. \ours{} uses only the third-person camera.}
  \label{tab:vpro}
  \centering
  \small
  \setlength{\tabcolsep}{2pt}
  \begin{tabular}{@{}llcc@{}}
    \toprule
    Type & Method & Stale$\uparrow$ & Corrupt.$\uparrow$ \\
    \midrule
    \multirow{3}{*}{VLA} & OpenVLA-OFT~\citep{openvlaoft} & 37.2 & 76.4 \\
    & $\pi_0$~\citep{pi0} & 32.9 & 70.9 \\
    & $\pi_{0.5}$~\citep{pi05} & 21.4 & 82.8 \\
    \midrule
    \multirow{3}{*}{WAM} & Fast-WAM~\citep{fastwam} & 21.7 & 81.3 \\
    & LingBot-VA~\citep{lingbotva} & 55.8 & 67.9 \\
    & LaWAM~\citep{lawam} & 10.0 & \textbf{86.0} \\
    \midrule
    JEPA & \ours{} & \textbf{58.9} & 83.8 \\
    \bottomrule
  \end{tabular}
\end{table}

\paragraph{Corrupted frames.} Under temporary corruption, \ours{} reaches 83.8\% over the 20 settings, as shown in Table~\ref{tab:vpro}. This is only 0.6 points below its success on the same initial states without corruption. The six models evaluated in LIBERO-VPro lose 12.5 to 29.1 points. \ours{} does equally well on black frames, which are seen in training, and on pixel noise, which is held out (83.9\% and 83.7\%). On corrupted frames, the mean learned gain drops from 0.75 to 0.12, so the belief follows the prediction until a clean image arrives. A GRU belief trained with the same corruptions reaches only 79.3\% and loses more than twice as much on the held-out noise. Our gain compares each image with the prediction instead of learning what corruptions look like, so it also rejects corruptions it has not seen.

\begin{table}[t]
  \caption{What the belief tracks. Linear-probe error (cm) on LIBERO-10 with one image every 100 steps: floor on clean latent states / right after an image / 15 to 19 chunks later.}
  \label{tab:probe}
  \centering
  \small
  \setlength{\tabcolsep}{4pt}
  \begin{tabular}{lcc}
    \toprule
    Method & End-effector$\downarrow$ & Moved object$\downarrow$ \\
    \midrule
    Hold & 22.0 / 23.6 / 46.2 & 17.2 / 17.2 / 17.8 \\
    GRU belief & 6.2 / 13.5 / 19.2 & 9.4 / 14.6 / 19.6 \\
    \ours{} & 4.7 / \phantom{0}5.3 / \phantom{0}7.2 & 9.5 / \phantom{0}9.7 / 10.9 \\
    \bottomrule
  \end{tabular}
\end{table}

\paragraph{Scene perturbations.} On LIBERO-Plus, \ours{} reaches 43.4\% averaged over six perturbation categories, without training on LIBERO-Plus data, as shown in Table~\ref{tab:main}. Without the robust branch, success drops to 20.1\%.

\subsection{Q3: Does \ours{} Perform Dead Reckoning?}
\label{sec:dr}

\emph{Dead reckoning} estimates the current position from known motion since the last fix. If \ours{} works this way, its belief should contain the physical state of the scene, and it should rely on the actions actually executed.

\paragraph{What does the belief track?} We fit linear probes on clean latent states to read out the end-effector position and the position of the moved object. We then apply them to the belief with one image every 100 steps. Table~\ref{tab:probe} shows the results. On LIBERO-10, the end-effector error of the belief grows only from 5.3 to 7.2\,cm between images, close to the 4.7\,cm floor on clean latent states. For the GRU belief, it grows from 13.5 to 19.2\,cm. The object error of the belief stays near its floor (9.7 to 10.9\,cm against 9.5\,cm), while that of the GRU grows from 14.6 to 19.6\,cm.

\begin{table}[t]
  \caption{Action interventions. Images are cut during steps 25 to 75, and the forward predictor receives different actions (success rate, \%, 3 seeds $\times$ 200 episodes).}
  \label{tab:interv}
  \centering
  \small
  \setlength{\tabcolsep}{4pt}
  \begin{tabular}{lcc}
    \toprule
    Actions given to the predictor & Spatial$\uparrow$ & LIBERO-10$\uparrow$ \\
    \midrule
    Executed (unmodified) & 73.7 & 75.7 \\
    Zero & 31.2 & 22.2 \\
    A random earlier chunk & \phantom{0}7.8 & 14.3 \\
    \midrule
    \rowcolor{gray!15}\multicolumn{3}{l}{\emph{Executed actions perturbed by noise}} \\
    Planned & 43.2 & 39.8 \\
    Executed & 56.3 & 57.3 \\
    \bottomrule
  \end{tabular}
\end{table}

\paragraph{Does the belief use the executed actions?} We cut all images during steps 25 to 75 and change the actions given to the forward predictor. Table~\ref{tab:interv} shows the results. Zero actions lower success from 73.7\% to 31.2\% on Spatial and from 75.7\% to 22.2\% on LIBERO-10. Actions from a random earlier chunk lower it further, to 7.8\% and 14.3\%. The belief thus relies on the actual action history, not just on the last image.

\paragraph{What if execution deviates from the plan?} We add noise to the actions sent to the robot during the same blind interval. Giving the predictor the executed rather than the planned actions raises success from 43.2\% to 56.3\% on Spatial and from 39.8\% to 57.3\% on LIBERO-10. As in dead reckoning, the robot tracks the consequences of what it actually did.

\subsection{Q4: Ablations and Representation Analysis}
\label{sec:analysis}

\begin{table}[t]
  \caption{Ablations (success rate, \%). L10: LIBERO-10; Cube: OGBench cube-double. Representation and robustness rows use single-suite models. Rollout rows compare the two predictors before belief training.}
  \label{tab:ablation}
  \centering
  \small
  \setlength{\tabcolsep}{3pt}
  \begin{tabular}{@{}lllrrr@{}}
    \toprule
    Variant & Suite & Protocol & Full$\uparrow$ & Abl.$\uparrow$ & Drop \\
    \midrule
    \rowcolor{gray!15}\multicolumn{6}{@{}l}{\emph{Representation learning}} \\
    w/o inverse dynamics & Spatial & Closed & 83.0 & 20.7 & 62.3 \\
     & L10 & Closed & 79.7 & 17.7 & 62.0 \\
    w/o joint prediction & Spatial & Every 100 & 67.5 & 61.0 & 6.5 \\
     & L10 & Every 100 & 37.7 & 33.5 & 4.2 \\
     & Cube & Every 25 & 23.7 & 17.3 & 6.3 \\
     & Cube & Rand.\ 0.2 & 28.7 & 18.7 & 10.0 \\
    w/o rank term & Spatial & Closed & 83.0 & 70.8 & 12.2 \\
     & Spatial & Every 50 & 69.3 & 60.0 & 9.3 \\
    \midrule
    \rowcolor{gray!15}\multicolumn{6}{@{}l}{\emph{Belief estimation}} \\
    One-step rollout & Goal & Every 50 & 87.5 & 74.8 & 12.7 \\
     & L10 & Every 50 & 58.0 & 43.3 & 14.7 \\
    Fixed gain (0.5) & Goal & Corruption & 90.4 & 57.0 & 33.4 \\
     & L10 & Corruption & 75.1 & 36.8 & 38.3 \\
    \midrule
    \rowcolor{gray!15}\multicolumn{6}{@{}l}{\emph{Visual robustness}} \\
    w/o robust branch & Goal & Plus & 42.8 & 4.0 & 38.8 \\
    \bottomrule
  \end{tabular}
\end{table}

\begin{figure}[t]
  \centering
  \includegraphics[width=\columnwidth]{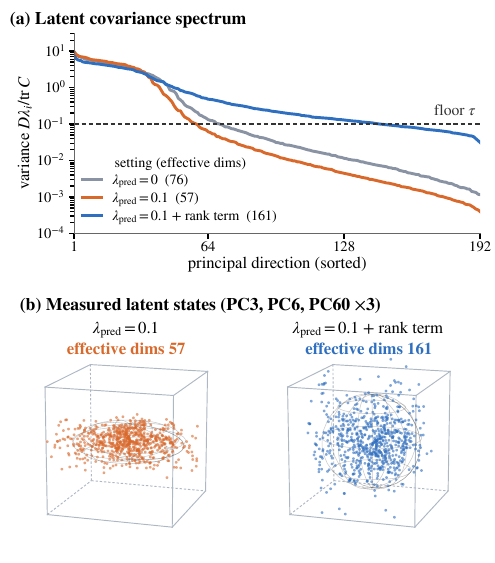}
  \caption{Prediction weight and latent rank on LIBERO-Spatial. (a) Normalized spectrum of the latent covariance, with the effective dimensionality in parentheses. The rank-preserving term lifts the weakest directions and leaves the dominant ones unchanged. (b) Latent states without (left) and with (right) the rank-preserving term on principal components 3, 6, and 60 (magnified three times), with their $2\sigma$ covariance ellipsoids.}
  \label{fig:dose}
\end{figure}

\paragraph{Prediction and inverse dynamics.} As shown in Table~\ref{tab:ablation}, the two Stage-1 objectives play different roles. If the encoder is trained only with prediction and SIGReg as in LeWM, and inverse dynamics is fitted afterwards, closed-loop success falls from about 80\% to 20\%. Inverse dynamics is what makes the latent space usable for control. Even when both latent spaces use the same CEM planner at inference, jointly learning inverse dynamics raises goal-reaching success on LIBERO-Goal from 47.3\% to 68.2\% (Appendix~\ref{app:baselines}). If the prediction loss is removed and a predictor is fitted afterwards, closed-loop success is unchanged. With one image every 100 steps, however, success drops by 4.2 to 6.5 points on Spatial and LIBERO-10. On the harder two-cube task of OGBench, it drops by 6 to 10 points. Joint prediction thus shapes a latent space in which rollouts stay accurate. This matters most when images are rare and the task is hard.

\paragraph{Belief update.} Predicting directly to the current step outperforms chaining one-step predictions by 12.7 and 14.7 points on Goal and LIBERO-10 with one image every 50 steps. A fixed gain of 0.5 or 1 is competitive with clean or sparse images. On LIBERO-10 with a random 10\% of images, a gain of 1 is even 6 points higher. Under temporary corruption, however, a fixed gain loses 33 to 44 points, as detailed in Appendix~\ref{app:ablation}.

\paragraph{Prediction weight and latent rank.} Prediction helps rollouts, but too much of it hurts control. Closed-loop success is flat for $\lambda_{\mathrm{pred}} \le 0.1$ and drops beyond it. With the rank-preserving term, $\lambda_{\mathrm{pred}} = 0.3$ and 1 lower closed-loop success on Spatial by 11 and 17 points. Larger weights also shrink the effective dimensionality of the latent space, the number of principal components that explain 99\% of the variance, as shown in Figure~\ref{fig:dose}. On Spatial, it falls from 76 at $\lambda_{\mathrm{pred}} = 0$ to 57 at $\lambda_{\mathrm{pred}} = 0.1$. The rank-preserving term lifts the weakest directions and raises it to 161. At $\lambda_{\mathrm{pred}} = 0.1$, removing the term lowers success on Spatial by 9 to 12 points. On single-suite LIBERO-10 models trained with equal weights ($\lambda_{\mathrm{pred}} = 1$), the term raises closed-loop success from 68.0\% to 76.5\% across three seeds. We therefore use the largest weight that does not hurt control, $\lambda_{\mathrm{pred}} = 0.1$, together with the rank-preserving term. Appendices~\ref{app:data_eff} and~\ref{app:ablation} further study held-out tasks, encoder choice, and $\lambda_{\mathrm{pred}}$.

\section{Conclusion}
\label{sec:conclusion}

We presented \ours{}, a JEPA-based architecture in which the world model is the core of execution rather than an auxiliary objective or a planner. Language-conditioned subgoals and goal-conditioned inverse dynamics let it complete long-horizon manipulation without expert actions or search. The forward predictor tracks the robot's own state, so it keeps acting when camera frames are missing, delayed, or corrupted. These results highlight two advantages of the JEPA architecture for control: with a suitable design, its encoder can learn a latent space suited to control without reconstructing pixels, and its predictor can also support execution itself by keeping track of the robot's state.

\paragraph{Limitations.} Our experiments use a single third-person camera without proprioception, and extending the belief to multiple views and proprioceptive inputs is a natural next step. Subgoals are proposed at a fixed interval of 25 steps, which could be adapted to the progress of the task. The belief is currently a point estimate, and modeling its uncertainty would let the robot decide when it needs a fresh image. Finally, all experiments are in simulation, and we plan to evaluate \ours{} on real robots, where missing, delayed, and corrupted frames arise naturally.

\section*{Impact Statement}

This paper aims to make robot control more reliable when vision is unreliable. Robots that keep acting without fresh images may also act on outdated beliefs, so deployment in the physical world should include safety mechanisms that stop the robot when its belief becomes too uncertain. We see no other societal consequences that need to be highlighted here.

\section*{AI Disclosure Statement}
We used an AI assistant (Claude, Anthropic) to help write code, run and track experiments, search the literature, and draft and edit the text. The authors designed the research, verified all results and references, and take full responsibility for the content.

\bibliographystyle{icml2027}
\bibliography{references}

\clearpage
\appendix
\onecolumn

\section{Implementation Details}
\label{app:hyper}

\subsection{Architecture and Hyperparameters}

Table~\ref{tab:hyper} lists the architecture and training hyperparameters of the unified LIBERO model.

\begin{table}[ht]
  \caption{Hyperparameters of \ours{} on LIBERO.}
  \label{tab:hyper}
  \centering
  \small
  \begin{tabular}{ll}
    \toprule
    \rowcolor{gray!15}\multicolumn{2}{l}{\emph{Stage 1: shared latent space}} \\
    Latent dimension $D$ & 192 \\
    Encoder & ResNet-18 + 32 spatial-softmax keypoints~\citep{deepspatial} \\
    Forward predictor $F$ & Transformer~\citep{transformer}, depth 4, width 192 \\
    Inverse dynamics $I$ & MLP, 2 hidden layers of 1024 \\
    Goal offset $k$ & 5--40 steps \\
    $\lambda_{\mathrm{pred}}$, $\lambda_{\mathrm{SIG}}$, $\lambda_{\mathrm{rank}}$ & 0.1, 0.04, 0.1 \\
    Rank floor $\tau$, $\epsilon$, queue size & 0.1, 0.01, 1024 \\
    Batch size, learning rate, steps & 128, $1.5 \times 10^{-4}$, 30k \\
    Robust branch split & after the second residual stage \\
    Robust post-alignment & 30k steps \\
    \midrule
    \rowcolor{gray!15}\multicolumn{2}{l}{\emph{Stage 2: subgoals and belief}} \\
    Subgoal predictor $G$ & MLP, 4 residual blocks of 1024 \\
    Subgoal horizon $K$, samples & 25 steps, 8 \\
    Subgoal targets beyond video end & clamped to the last frame \\
    Multi-step predictor $P$ & MLP, 4 layers of 1024, up to 6 chunks, 20k steps \\
    Gain $\kappa$ & MLP, hidden 512 \\
    Auxiliary weight $w$ & 0.5 \\
    Whole-frame corruption & 30\% of sequences, 10--40\% of their frames \\
    Belief training steps & 24k \\
    \bottomrule
  \end{tabular}
\end{table}

\subsection{Training Data}
\label{app:data}

\paragraph{Interaction data.} The interaction data of LIBERO are collected in simulation from states along the training demonstrations. Segments start at regular intervals along each demonstration and run for 40 steps. In each segment, the arm actions are either the demonstration actions plus Gaussian noise, with a scale drawn from 0.3, 0.6, 1, and 2 times the action standard deviation, or uniform random actions. With probability 0.25, the gripper command is also flipped for a window of 5 to 19 steps. The demonstration actions thus only steer the robot through task-relevant states. They are never used as targets. In total, the 40 tasks have about 117k segments and 4.8M frames, or 2.5k to 3.3k segments per task.

\paragraph{Demonstration videos.} The subgoal predictor uses the frames of the LIBERO demonstrations without their actions. We use 50 demonstrations per task for LIBERO-10 and Goal and 45 for Spatial and Object, whose remaining 5 are held out. Table~\ref{tab:app_data} summarizes which data each component uses.

\paragraph{Other benchmarks.} On OGBench, all components are trained only on the official visual play data. These are collected by scripted policies that interact with the objects at random, independently of the evaluation goals. Push-T provides only expert demonstrations, so inverse dynamics on Push-T is trained on them. This is the only setting in which \ours{} learns from expert actions.

\begin{table}[ht]
  \caption{Training data and supervision of each component on LIBERO.}
  \label{tab:app_data}
  \centering
  \small
  \begin{tabular}{lll}
    \toprule
    Component & Training data & Supervision \\
    \midrule
    Encoder $E$, forward predictor $F$ & Interaction trajectories & Next latent state, SIGReg, rank term \\
    Inverse dynamics $I$ & Interaction trajectories & Executed actions \\
    Robust branch $R$ & Interaction frames, augmented & Clean latent states $E(x)$ \\
    Subgoal predictor $G$ & Demonstration videos, no actions & Latent displacement over 25 steps \\
    Multi-step predictor $P$ & Interaction trajectories & Latent state after the executed actions \\
    Gain $\kappa$ & Interaction trajectories, frames dropped or corrupted & Clean latent states $E(x)$ \\
    \bottomrule
  \end{tabular}
\end{table}

\subsection{Training and Inference Details}
\label{app:details}

\paragraph{Subgoals.} Every $K = 25$ steps, $G$ proposes a new subgoal from the current belief. We draw 8 samples of the displacement and use their mean, because individual samples vary and a slightly misplaced subgoal can make a grasp miss. Between two subgoals, the inverse dynamics model receives the remaining horizon $r$, which counts down from 25 and is clipped to the 5 to 40 step range seen in training. A horizon of 25 steps lies in the middle of this range. Much shorter subgoals were less reliable in early experiments.

\paragraph{Forward predictors.} The one-step predictor $F$ is trained jointly with the encoder in Stage~1 and predicts the latent state one chunk ahead. The multi-step predictor $P$ is trained afterwards in the frozen latent space. It takes the last belief and up to 6 executed chunks and predicts the latent state reached after them. For gaps longer than 6 chunks, $P$ restarts from the predicted belief every 6 chunks.

\paragraph{Delayed images.} The delay of an image is not given. We compare its latent state with the current prediction and with the beliefs of the last 6 chunks. If a past belief is closer than 0.8 times the distance to the current prediction, we treat the image as delayed to that chunk. The image is then fused with the belief of that chunk and rolled forward by $P$ with the actions executed since.

\paragraph{Robust branch.} The robust branch $R$ shares the first two residual stages of the encoder and keeps its own copy of the later ones. During Stage~1, it learns to map both augmented and clean images onto the clean latent state,
\begin{equation}
  \mathcal{L}_{\mathrm{rob}} = \big\| R(\mathrm{aug}(x)) - \mathrm{sg}\,E(x) \big\|_{\sigma}^2 + \big\| R(x) - \mathrm{sg}\,E(x) \big\|_{\sigma}^2,
\end{equation}
where $\mathrm{aug}$ applies random image augmentations, $\mathrm{sg}$ is the stop-gradient, and $\|\cdot\|_{\sigma}$ normalizes each latent dimension by its variance. $\mathcal{L}_{\mathrm{rob}}$ updates only the layers of $R$ after the split. After Stage~1, $R$ is aligned to the frozen encoder for another 30k steps~\citep{secant}. The control latent space is therefore the same with and without $R$.

\paragraph{Belief training.} The gain, the multi-step predictor, and the robust branch are trained jointly on sequences sampled from the interaction data. The robust branch starts from its alignment above and is fine-tuned with a learning rate of $10^{-5}$. In each sequence, frames are dropped at random or at fixed intervals, and arriving images are delayed by 0, 1, or 3 chunks, using the true delay for alignment. In 30\% of the sequences, 10 to 40\% of the frames are replaced by frames from other episodes, solid-color frames, heavy blur, or large occluding blocks. Pixel noise is never used. The targets are the clean latent states $E(x_t)$ of the frozen encoder.

\section{Evaluation Protocols}
\label{app:protocols}

\subsection{Observation Protocols}

Table~\ref{tab:app_protocols} lists the observation protocols. Actions are executed in chunks of 5 steps, and images can arrive only at chunk boundaries. In the burst protocol, a two-state Markov chain switches between receiving and dropping images, with an average gap of 10 chunks. The frozen stream of LIBERO-VPro repeats one image for a long period. The replayed stream shows images from earlier in the episode. The temporary corruption of LIBERO-VPro covers 1 to 3 scattered or consecutive chunks, or the chunks around one of five manipulation phases. With black frames or pixel noise, this gives 20 settings.

\begin{table}[ht]
  \caption{Observation protocols. One chunk is 5 steps.}
  \label{tab:app_protocols}
  \centering
  \small
  \begin{tabular}{ll}
    \toprule
    Protocol & Description \\
    \midrule
    Closed & An image before every chunk \\
    Every 25 / 50 / 100 & One image every 25, 50, or 100 steps \\
    Rand.\ 0.2 / 0.1 & An image at each chunk with probability 20\% or 10\% \\
    Burst & Drops from a two-state Markov chain, average gap of 10 chunks \\
    Delay 1 / 3 / 5 & Each image is 1, 3, or 5 chunks old (LIBERO-VPro) \\
    Frozen / Replay & A frozen stream or a replay of earlier images (LIBERO-VPro) \\
    Temporary corruption & Black or noise frames in 20 settings (LIBERO-VPro) \\
    LIBERO-Plus & Persistent scene changes in six categories \\
    \bottomrule
  \end{tabular}
\end{table}

\subsection{Baselines}
\label{app:baselines}

\paragraph{Hold.} Hold uses the trained \ours{} model, including the subgoal predictor and inverse dynamics. Without a new image, it reuses the latent state of the last image instead of the belief.

\paragraph{Chunking.} Chunking trains the encoder and inverse dynamics without the prediction loss. Its inverse dynamics outputs a whole action chunk of 25 or 40 steps toward the subgoal. When an image arrives, it plans a new chunk. Without an image, it continues the current chunk. When the chunk runs out before the next image, it plans again from the last image.

\paragraph{GRU belief.} The GRU belief replaces $P$ and $\kappa$ with a GRU cell of width 1024 (about 5.4M parameters, compared with 3.4M for $P$ and $\kappa$). At each chunk, it receives the observed latent state, its difference to the previous belief, the previous belief, a flag for whether an image is present, and the executed chunk. It outputs a residual update of the belief and starts as Hold. It is trained on the same sequences, with the same drops, corruptions, and targets as our belief. Under delays, it gets the same time alignment: its state is rewound to when the late image was taken and replayed with the executed actions.

\paragraph{Expert BC.} Expert BC uses the same ResNet-18 encoder, the same third-person images, and the same T5 instruction embedding as \ours{}. It is trained on the expert demonstrations of each suite to output 25-step action chunks with an L1 loss. When an image arrives, it plans a new chunk. Without an image, it continues the current chunk.

\paragraph{Expert BC with our predictor.} We train a multi-step predictor with the same recipe as $P$ in the frozen feature space of the BC encoder. Without an image, BC acts every chunk from the predicted feature instead of continuing its chunk.

\paragraph{Planning with CEM.} CEM replaces inverse dynamics at inference and searches over actions with the forward model $F$, without retraining. It starts from zero actions and runs 10 iterations with 300 samples and 30 elites, scoring each sample by the latent distance between the predicted state at the goal time and the goal. It executes the first chunk and then plans again. We compare the latent space of \ours{} with one trained only with prediction and SIGReg as in LeWM (w/o inverse dynamics in Table~\ref{tab:ablation}), whose inverse dynamics is fitted afterwards. In goal reaching, the subgoal predictor is not used. Each episode starts from the simulator state of a demonstration held out from the interaction data, and the latent state of the frame 25 steps later is the goal. The robot has 50 steps, and it succeeds if the end effector and every object come within 3\,cm of their positions in the goal state. In full tasks, only inverse dynamics is replaced, and the subgoals and the belief are unchanged. Each setting uses 200 episodes per suite for each of 3 seeds, matched across latent spaces and controllers. As shown in Table~\ref{tab:app_cem}, CEM in the latent space of \ours{} completes part of the full long-horizon tasks, while CEM in the LeWM-style latent space almost always fails. Much of the gap to inverse dynamics comes from the gripper: on Goal, replacing only the gripper command of inverse dynamics with that of CEM lowers closed-loop success from 96.0\% to 48.0\% (one seed). A decision takes about 400\,ms with CEM and 12\,ms with inverse dynamics.

\begin{table}[ht]
  \caption{Planning with CEM in two latent spaces (success rate, \%). LeWM-style: encoder trained only with prediction and SIGReg. Full-task rows average the four LIBERO suites.}
  \label{tab:app_cem}
  \centering
  \small
  \begin{tabular}{lcccc}
    \toprule
     & \multicolumn{2}{c}{CEM} & \multicolumn{2}{c}{Inverse dynamics} \\
    \cmidrule(lr){2-3}\cmidrule(lr){4-5}
    Setting & \ours{} & LeWM-style & \ours{} & LeWM-style \\
    \midrule
    Goal reaching, Goal & 68.2 & 47.3 & 88.2 & 74.5 \\
    Goal reaching, LIBERO-10 & 18.7 & 12.8 & 25.3 & 17.5 \\
    Full task, closed & 19.7 & 2.6 & 85.6 & 38.0 \\
    Full task, every 50 & 10.3 & 1.4 & 75.7 & 27.2 \\
    \bottomrule
  \end{tabular}
\end{table}

\subsection{Statistical Evaluation}

Unless noted, each result uses 3 training seeds and 200 episodes per suite and protocol, that is, 20 episodes for each of the 10 tasks. Episodes are matched across methods by task and initial state. Random drops, delays, and corruptions depend only on the task and the episode, so matched episodes see the same observation stream. We compare two methods with a two-sided sign test over matched episodes in which exactly one method succeeds. The fixed-gain ablation uses 100 episodes per suite and setting, and the held-out experiments use 50 episodes per task.

\section{Data Efficiency and Generalization}
\label{app:data_eff}

\subsection{Number of Demonstration Videos}

Only the subgoal predictor uses demonstration videos. For four tasks, one from each suite, we retrain only the subgoal predictor with 0, 5, 10, or 20 videos of these tasks and keep all interaction data. Table~\ref{tab:app_videos} reports the mean over the four tasks. With 5 videos, closed-loop success is 77.5\%, compared with 80.8\% with all videos. Without videos, success is zero, so the instruction alone does not specify the task.

\begin{table}[ht]
  \caption{Number of demonstration videos for four tasks (success rate, \%, mean over the tasks, 2 seeds $\times$ 50 episodes per task). Tasks: LIBERO-10 soup and tomato sauce in the basket, Goal bowl on the plate, Spatial bowl next to the cookie box onto the plate, and Object pudding in the basket.}
  \label{tab:app_videos}
  \centering
  \small
  \begin{tabular}{lccc}
    \toprule
    Videos per task & Closed & Rand.\ 0.2 & Every 50 \\
    \midrule
    0 & 0.0 & 0.0 & 0.0 \\
    5 & 77.5 & 78.5 & 73.8 \\
    10 & 76.0 & 76.5 & 74.2 \\
    20 & 79.2 & 77.5 & 76.5 \\
    All (45--50) & 80.8 & 76.0 & 70.5 \\
    \bottomrule
  \end{tabular}
\end{table}

\subsection{Held-Out Interaction Data}

We next remove all interaction data of five tasks from training and provide only 5 action-free videos for each. The control arm is the model trained on all data with the same 5 videos. Both arms use the Stage-1 model with its own one-step predictor. Table~\ref{tab:app_heldout} shows the results. Inverse dynamics transfers to tasks whose skills appear in other tasks of the same scene. The held-out model reaches 100\% on placing the pudding in the basket and 84\% on the Spatial bowl task. It fails on opening the middle drawer, a skill that no other task in its scene requires, and on the two-object LIBERO-10 task. Under missing frames, the held-out tasks degrade more, since the forward predictor has not seen their interaction.

\begin{table}[ht]
  \caption{Held-out interaction data: held-out / all data (success rate, \%, 3 seeds $\times$ 50 episodes).}
  \label{tab:app_heldout}
  \centering
  \small
  \begin{tabular}{lccc}
    \toprule
    Task & Closed & Rand.\ 0.2 & Every 50 \\
    \midrule
    Object: pudding in the basket & 100.0 / 99.3 & 72.7 / 96.7 & 40.7 / 83.3 \\
    Spatial: bowl next to the cookie box onto the plate & 84.0 / 92.0 & 10.7 / 81.3 & \phantom{0}1.3 / 78.0 \\
    Goal: bowl on the plate & 64.0 / 96.0 & 83.3 / 93.3 & 86.7 / 88.7 \\
    Goal: open the middle drawer & \phantom{00}0.0 / 98.0 & \phantom{0}0.0 / 93.3 & \phantom{0}0.0 / 82.7 \\
    LIBERO-10: soup and tomato sauce in the basket & \phantom{00}2.7 / 28.7 & \phantom{0}2.7 / 15.3 & \phantom{0}0.0 / \phantom{0}4.7 \\
    \bottomrule
  \end{tabular}
\end{table}

\section{Robustness to Unreliable Vision}
\label{app:robust}

\subsection{Missing Frames on Spatial and Object}

Table~\ref{tab:app_baselines} complements Table~\ref{tab:baselines}. We also report chunking with 40-step chunks. As on LIBERO-10 and Goal, chunking is close to \ours{} only when images arrive every 25 steps. Longer chunks help with random drops but still fail with one image every 50 steps.

\begin{table}[ht]
  \caption{Missing frames on LIBERO-Spatial and LIBERO-Object (success rate, \%).}
  \label{tab:app_baselines}
  \centering
  \small
  \setlength{\tabcolsep}{4pt}
  \begin{tabular}{llcccc}
    \toprule
    Suite & Method & Every 25 & Rand.\ 0.2 & Rand.\ 0.1 & Every 50 \\
    \midrule
    \multirow{4}{*}{Spatial} & Hold & 2.0 & 5.5 & 0.7 & 0.2 \\
    & Chunking (25) & 70.3 & 23.3 & 5.5 & 2.2 \\
    & Chunking (40) & 69.0 & 32.8 & 13.0 & 0.8 \\
    & \ours{} & \textbf{70.7} & \textbf{69.0} & \textbf{64.5} & \textbf{64.8} \\
    \midrule
    \multirow{4}{*}{Object} & Hold & 2.3 & 6.0 & 0.2 & 0.0 \\
    & Chunking (25) & 89.7 & 30.0 & 6.3 & 0.3 \\
    & Chunking (40) & 90.2 & 50.2 & 16.3 & 0.0 \\
    & \ours{} & \textbf{94.5} & \textbf{95.5} & \textbf{93.0} & \textbf{93.8} \\
    \bottomrule
  \end{tabular}
\end{table}

\subsection{Unseen Observation Patterns}

We train \ours{} and the GRU belief only with random frame drops and evaluate them on other patterns. Table~\ref{tab:app_ood} shows the results. The forward predictor transfers to fixed intervals, bursts, and delays. With a delay of 3 chunks, \ours{} wins by 40 to 76 points, although the GRU receives the same time alignment. We also test two streams that combine several patterns. In ``Rand.\ delay'', every image is delayed by a random 0 to 5 chunks. In ``Mixed'', each image is dropped with probability 30\%, delayed by a random 0 to 3 chunks, and replaced by a black or noise frame with probability 10\%. \ours{} leads by 33 to 55 points under random delays and by 14 to 30 points under mixed streams. Overall, \ours{} is better in 26 of the 28 unseen settings. Both exceptions are the two fixed intervals on LIBERO-10, where the GRU is slightly better.

\begin{table}[ht]
  \caption{Trained with random drops only: \ours{} / GRU belief (success rate, \%). Random 0.2 is in distribution.}
  \label{tab:app_ood}
  \centering
  \small
  \setlength{\tabcolsep}{3pt}
  \begin{tabular}{lcccccccc}
    \toprule
    Suite & Rand.\ 0.2 & Every 25 & Every 50 & Burst 5 & Burst 10 & Delay 3 & Rand.\ delay & Mixed \\
    \midrule
    LIBERO-10 & 56.5/52.2 & 41.8/48.2 & 39.7/42.0 & 64.0/61.8 & 61.7/58.5 & 68.8/20.7 & 71.3/38.8 & 62.2/40.5 \\
    Goal & 83.2/74.3 & 78.3/73.8 & 74.3/68.5 & 85.0/79.8 & 83.7/77.5 & 78.5/38.2 & 80.2/47.3 & 75.5/61.2 \\
    Spatial & 73.3/64.0 & 71.2/66.8 & 68.8/53.7 & 74.5/70.3 & 76.5/68.7 & 74.7/22.3 & 77.2/39.0 & 71.3/55.8 \\
    Object & 83.2/75.5 & 79.5/78.0 & 65.2/55.7 & 91.0/86.0 & 88.7/80.2 & 95.3/19.0 & 94.5/40.0 & 93.2/63.3 \\
    \bottomrule
  \end{tabular}
\end{table}

\subsection{Corruption Training}

Table~\ref{tab:app_corr} compares \ours{} with the same belief trained without whole-frame corruption. Corruption training raises success under temporary corruption from 72.5\% to 83.8\%. It also raises the staleness score from 51.7\% to 58.9\%, mainly through the frozen and replayed streams (from 9.8\% and 10.8\% to 29.7\% and 27.7\%). We observe no statistically significant differences on the remaining protocols, except for a small improvement with one image every 25 steps ($p = 0.01$). The robustness to missing and delayed frames is thus present without corruption training.

\begin{table}[ht]
  \caption{Belief trained with and without whole-frame corruption (success rate, \%, averaged over four suites and 3 seeds).}
  \label{tab:app_corr}
  \centering
  \small
  \setlength{\tabcolsep}{4pt}
  \begin{tabular}{lcc}
    \toprule
    Protocol & Without & With (\ours{}) \\
    \midrule
    Closed & 86.1 & 85.6 \\
    Every 25 / Every 50 & 78.9 / 75.8 & 80.8 / 75.7 \\
    Rand.\ 0.2 / Rand.\ 0.1 & 80.8 / 74.1 & 80.4 / 74.8 \\
    Burst & 81.5 & 81.2 \\
    Delay 1 / 3 / 5 & 79.5 / 79.5 / 78.7 & 79.1 / 79.8 / 78.0 \\
    LIBERO-Plus & 43.5 & 43.4 \\
    LIBERO-VPro stale & 51.7 & \textbf{58.9} \\
    LIBERO-VPro corrupted & 72.5 & \textbf{83.8} \\
    \bottomrule
  \end{tabular}
\end{table}

\section{Analysis of Dead Reckoning}
\label{app:dr}

\subsection{Linear Probes}

We record the belief, the clean latent state $E(x_t)$, and the simulator state at every chunk. For each suite, one ridge-regression probe per target is fitted on the clean latent states of 70\% of the episodes and evaluated on the other 30\%. Hold, the GRU belief, and \ours{} share the same encoder, so they share the probe. The split is by episode and is the same for all methods. The error is the Euclidean distance in centimeters between the decoded and the true position. The moved object is the task-relevant object with the largest displacement in each episode. Table~\ref{tab:app_probe} groups the errors by the number of chunks since the last image.

``Floor'' is the probe error on the clean latent states of the same test episodes. It differs across methods because each method visits different states during its episodes.

\begin{table}[ht]
  \caption{Probe error (cm) on the belief with one image every 100 steps: floor / right after an image / 15 to 19 chunks later. 3 seeds.}
  \label{tab:app_probe}
  \centering
  \small
  \setlength{\tabcolsep}{4pt}
  \begin{tabular}{lccc}
    \toprule
    Method & L10 end-effector & L10 moved objects & Goal end-effector \\
    \midrule
    Hold & 22.0 / 23.6 / 46.2 & 17.2 / 17.2 / 17.8 & 16.8 / 13.8 / 54.1 \\
    GRU belief & 6.2 / 13.5 / 19.2 & 9.4 / 14.6 / 19.6 & 4.3 / 5.5 / 10.6 \\
    \ours{} & 4.7 / \phantom{0}5.3 / \phantom{0}7.2 & 9.5 / \phantom{0}9.7 / 10.9 & 4.0 / 3.9 / \phantom{0}9.5 \\
    \bottomrule
  \end{tabular}
\end{table}

\subsection{Belief Correction}

When an image arrives after a blind interval, the belief should move back toward the true state. Table~\ref{tab:app_correction} reports the end-effector error on LIBERO-10 in the chunk just before such an image and in the chunk where it is fused. Only images after at least 3 chunks without images are counted. These windows differ from Table~\ref{tab:probe}, which averages over all chunks 15 to 19 chunks after an image and over all chunks with an image. The belief of \ours{} drifts less and returns closer to the floor after the image.

\begin{table}[ht]
  \caption{End-effector error (cm) on LIBERO-10 with one image every 100 steps, before and after an image is fused.}
  \label{tab:app_correction}
  \centering
  \small
  \begin{tabular}{lcc}
    \toprule
    Method & Before the image & After the image \\
    \midrule
    GRU belief & 20.0 & 14.9 \\
    \ours{} & \phantom{0}7.6 & \phantom{0}4.9 \\
    \bottomrule
  \end{tabular}
\end{table}

\subsection{Action Interventions}

All interventions in Table~\ref{tab:interv} use a single blind interval from step 25 to step 75, that is, 10 chunks. Outside this interval, an image arrives at every chunk. This differs from the periodic protocols of Table~\ref{tab:main}. ``Zero'' and ``A random earlier chunk'' change only the actions given to the forward predictor, and the robot executes the planned actions as usual. The random earlier chunk is drawn from the chunks executed before the blind interval in the same episode. In the noise experiments, each chunk sent to the robot is shifted by an offset drawn from $\mathcal{N}(0, 0.2^2)$ on the three translation dimensions of the normalized action. ``Planned'' gives the predictor the actions before the offset, and ``Executed'' gives it the actions actually sent. The random draws depend only on the task and the episode, so all conditions see the same perturbations and are paired with the unmodified runs.

\section{Additional Ablations}
\label{app:ablation}

\subsection{Learned versus Fixed Gain}

Table~\ref{tab:app_gain} replaces the learned gain with a constant one. With clean images, a random 10\% of images, or a delay of 3 chunks, a constant gain of 0.5 or 1 is close to the learned gain. On LIBERO-10 with a random 10\% of images, a gain of 1 is even 6 points higher. Under temporary corruption, only the learned gain rejects the corrupted frames. A gain of 0 ignores every image after the first, but $P$ still restarts from the belief whenever an image arrives. With an image at every chunk, it thus chains one-chunk predictions over the whole episode and fails. With a random 10\% of images, it predicts up to 6 chunks at a time.

\begin{table}[ht]
  \caption{Learned versus fixed gain (success rate, \%, 3 seeds $\times$ 100 episodes). Corruption: mean over black and noise frames in 3 scattered chunks, 3 consecutive chunks, and the grasp and transport phases.}
  \label{tab:app_gain}
  \centering
  \small
  \setlength{\tabcolsep}{4pt}
  \begin{tabular}{lcccccccc}
    \toprule
    & \multicolumn{4}{c}{LIBERO-10} & \multicolumn{4}{c}{LIBERO-Goal} \\
    \cmidrule(lr){2-5} \cmidrule(lr){6-9}
    Gain & Closed & Rand.\ 0.1 & Delay 3 & Corruption & Closed & Rand.\ 0.1 & Delay 3 & Corruption \\
    \midrule
    0 (prediction only) & 0.0 & 29.7 & 17.3 & 0.0 & 50.0 & 73.7 & 77.0 & 56.1 \\
    0.5 & 76.0 & 52.3 & 68.7 & 36.8 & 94.3 & 83.3 & 86.3 & 57.0 \\
    1 (observation only) & 78.7 & 61.7 & 68.3 & 30.7 & 94.0 & 83.7 & 85.7 & 50.5 \\
    Learned (\ours{}) & 74.0 & 55.7 & 67.3 & 75.1 & 94.3 & 84.7 & 85.3 & 90.4 \\
    \bottomrule
  \end{tabular}
\end{table}

\subsection{Encoder}

The latent space must be learned for control. Table~\ref{tab:app_encoder} compares the keypoint ResNet-18 with a ViT-tiny encoder~\citep{vit} trained from scratch as in LeWM. Both use the same training and the same belief, trained for 6k steps without whole-frame corruption. The ViT latent space makes both the inverse dynamics and the subgoal predictor less accurate, and the errors compound over long tasks. On LIBERO-Goal, frozen DINOv3~\citep{dinov3} features reach 41.8\% closed-loop success.

\begin{table}[ht]
  \caption{Encoder choice (closed-loop success rate, \%). ViT-tiny: 2 seeds; ResNet-18: 3 seeds.}
  \label{tab:app_encoder}
  \centering
  \small
  \begin{tabular}{lcccc}
    \toprule
    Encoder & LIBERO-10 & Goal & Spatial & Object \\
    \midrule
    ViT-tiny (from scratch) & \phantom{0}4.2 & 61.0 & 16.2 & 78.8 \\
    Keypoint ResNet-18 & 78.8 & 95.3 & 75.3 & 96.2 \\
    \bottomrule
  \end{tabular}
\end{table}

\subsection{Prediction Weight and Rank Preservation}

Table~\ref{tab:app_lambda} lists results under different prediction weights, with the same belief as in Table~\ref{tab:app_encoder}. Weights up to 0.1 leave control unchanged, while 0.3 and 1 lower closed-loop success on LIBERO-10 and Spatial by 11 to 17 points. Removing the rank-preserving term at $\lambda_{\mathrm{pred}} = 0.1$ changes the averages little. On Spatial, it lowers success by 5.0 points with one image every 25 steps ($p = 0.007$).

\begin{table}[ht]
  \caption{Prediction weight and rank preservation (success rate, \%). Closed loop per suite and the mean with one image every 50 steps.}
  \label{tab:app_lambda}
  \centering
  \small
  \begin{tabular}{lccccccc}
    \toprule
    $\lambda_{\mathrm{pred}}$ & Rank term & Seeds & LIBERO-10 & Goal & Spatial & Object & Every 50 (mean) \\
    \midrule
    0.03 & yes & 2 & 76.5 & 94.0 & 80.5 & 96.5 & 75.5 \\
    0.1 & no & 3 & 75.8 & 95.2 & 74.7 & 99.0 & 74.7 \\
    0.1 (\ours{}) & yes & 3 & 78.8 & 95.3 & 75.3 & 96.2 & 74.9 \\
    0.3 & yes & 1 & 66.5 & 93.5 & 64.5 & 99.5 & 70.3 \\
    1 & yes & 1 & 67.0 & 92.5 & 58.5 & 99.0 & 70.6 \\
    \bottomrule
  \end{tabular}
\end{table}

\subsection{Behavior Cloning on Interaction Data}
\label{app:bc_int}

We test whether the non-expert interaction data alone yields a policy by imitation. We train the expert BC baseline of Appendix~\ref{app:baselines} with the same architecture, training schedule, and evaluation, but on the LIBERO-10 interaction data used to train inverse dynamics, with the executed actions as targets. A second variant uses only the segments with uniformly random arm actions. Table~\ref{tab:app_bc_int} compares them with \ours{} trained on LIBERO-10 alone. Imitating the interaction data reaches only 28.5\%, and the random segments alone never succeed. \ours{} uses the same interaction data for inverse dynamics and the belief, together with action-free videos for subgoals, and reaches 78.0\%.

\begin{table}[ht]
  \caption{Behavior cloning on the interaction data (LIBERO-10, closed loop, success rate, \%, 3 seeds $\times$ 200 episodes). All policies are trained on LIBERO-10 only.}
  \label{tab:app_bc_int}
  \centering
  \small
  \begin{tabular}{llc}
    \toprule
    Policy & Action supervision & Success \\
    \midrule
    Expert BC & Expert demonstrations & 72.0 \\
    BC & Non-expert interaction & 28.5 \\
    BC & Random-action segments only & \phantom{0}0.0 \\
    \ours{} & Non-expert interaction & \textbf{78.0} \\
    \bottomrule
  \end{tabular}
\end{table}

\section{OGBench and Push-T}
\label{app:ogb}

\paragraph{OGBench.} Table~\ref{tab:app_ogb_ref} compares the closed-loop results with the offline goal-conditioned methods evaluated by OGBench on the same visual play datasets and five evaluation goals. \ours{} is second only to HIQL~\citep{hiql} in all three environments and is well above the other five methods. Table~\ref{tab:app_ogb} reports sparse and delayed images. \ours{} fails on puzzle-3x3 (0--2\%).

\paragraph{Push-T.} We follow the official protocol of LeWM, with one image every 25 steps. Since the Push-T data of LeWM consist of expert demonstrations, inverse dynamics on Push-T is trained on them. \ours{} reaches 94.2\%, compared with 90.7\% for our reproduction of INTACT~\citep{intact} and 15.8\% for holding the last image. Per sampling seed, \ours{} reaches 92.0, 94.0, and 96.7, and INTACT reaches 92, 89, and 91 on the same episodes.

\begin{center}
  \begin{minipage}[t]{0.47\textwidth}
  \captionof{table}{OGBench closed-loop success rate (\%) on the visual play datasets. Baseline numbers are from \citet{ogbench} (4 seeds); \ours{} uses 3 seeds.}
  \label{tab:app_ogb_ref}
    \centering
  \small
  \setlength{\tabcolsep}{4pt}
  \begin{tabular}{lccc}
    \toprule
    Method & cube-single & cube-double & scene \\
    \midrule
    GCBC & 5 & 1 & 12 \\
    GCIVL & 60 & 10 & 25 \\
    GCIQL & 30 & 1 & 12 \\
    QRL & 41 & 5 & 10 \\
    CRL & 31 & 2 & 11 \\
    HIQL~\citep{hiql} & \textbf{89} & \textbf{39} & \textbf{49} \\
    \midrule
    \ours{} & 85.7 & 31.7 & 38.7 \\
    \bottomrule
  \end{tabular}
  \end{minipage}\hfill
  \begin{minipage}[t]{0.49\textwidth}
  \captionof{table}{OGBench and Push-T (success rate, \%). OGBench protocols: one image every 5 chunks, random 20\%, delay of 2 chunks.}
  \label{tab:app_ogb}
    \centering
  \small
  \setlength{\tabcolsep}{4pt}
  \begin{tabular}{lcccc}
    \toprule
    Environment & Closed & Every 5 ch. & Rand.\ 0.2 & Delay 2 \\
    \midrule
    cube-single & 85.7 & 51.3 & 61.7 & 54.0 \\
    cube-double & 31.7 & 23.7 & 28.7 & 24.3 \\
    scene & 38.7 & 37.0 & 32.0 & 35.0 \\
    \midrule
    & Closed & Every 25 st. & Rand.\ 0.2 & Delay 2 \\
    \midrule
    Push-T, \ours{} & 95.7 & \textbf{94.2} & 94.8 & 94.1 \\
    Push-T, INTACT & -- & 90.7 & -- & -- \\
    Push-T, hold & -- & 15.8 & 22.3 & 9.3 \\
    \bottomrule
  \end{tabular}
  \end{minipage}
\end{center}

\end{document}